\documentclass[conference,a4paper]{IEEEtran}
\IEEEoverridecommandlockouts

\usepackage[hidelinks]{hyperref}
\usepackage[cmex10]{amsmath}
\usepackage{amssymb,amsfonts}
\usepackage{dblfloatfix}

\usepackage[ruled,vlined]{algorithm2e}
\usepackage{graphicx}
\graphicspath{{Figures/PDF/}{Figures/PNG/}}

\usepackage{booktabs}
\usepackage{siunitx}
\usepackage[numbers,compress]{natbib}
\usepackage{texnames}
\usepackage{bm,bbm}
\usepackage{orcidlink}

\usepackage[a4paper,hmargin=22mm,top=25mm,bottom=25mm]{geometry}

\usepackage{eso-pic}
\newcommand{\pubref}{\textbf{Ref:} \href{https://doi.org/10.1109/IGARSS55030.2025.11242904}{\textit{IEEE International Geoscience and Remote Sensing Symposium (IGARSS)}}, pages 6270--6274, Brisbane, Australia, August 2025.}
\AddToShipoutPictureFG*{\AtPageUpperLeft{%
  \raisebox{-16mm}[0pt][0pt]{\makebox[\paperwidth]{\footnotesize\pubref}}}}

\begin{document}

\title{\uppercase{Spatio-Temporal Transformers \\ for Long Term NDVI Prediction}
}

\author{
\IEEEauthorblockN{Ido Faran\textsuperscript{1},  Nathan S. Netanyahu\textsuperscript{1,2}, 
Elena Roitberg\textsuperscript{3}, Maxim Shoshany\textsuperscript{3}, Fadi Kizel\textsuperscript{3}}
\IEEEauthorblockA{\textsuperscript{1}\textit{Dept. of Computer Science and Artificial Intelligence, Bar-Ilan University}, Ramat-Gan 5290002, Israel}
\IEEEauthorblockA{\textsuperscript{2}\textit{Dept. of Computer Science, College of Law and Business}, Ramat-Gan 5257346, Israel}
\IEEEauthorblockA{\textsuperscript{3}\textit{Faculty of Civil and Environmental Engineering, Technion Israel Institute of Technology}, Haifa 3200003, Israel}
}

\maketitle
\begin{abstract}
Satellite Image Time Series (SITS) analysis is essential for understanding environmental dynamics and forecasting future trends. This study introduces a novel spatio-temporal transformer-based model for long-term Normalized Difference Vegetation Index (NDVI) prediction, leveraging Landsat data to address the challenges of modeling complex spatial and temporal dependencies in remote sensing. The proposed framework integrates spatial, temporal, and location-specific embeddings with a transformer architecture, enabling accurate predictions across diverse temporal horizons and spatial scales. By combining a scalable embedding framework with self-supervised learning using both spatial and temporal masking, the model effectively learns robust representations without the need for extensive labeled datasets. A comprehensive evaluation on Mediterranean landscapes demonstrates the model's ability to capture intricate spatio-temporal dependencies and predict NDVI trends effectively. This work bridges a critical gap in remote sensing by offering a unified approach for capturing intricate spatio-temporal and long-term dependencies, providing valuable insights into environmental change, and improving the analysis of dynamic ecosystems.
\end{abstract}


\section{Introduction}

For over half a century, Earth observation satellites have been gathering extensive data on the planet's surface and ecosystems. Organised as Satellite Image Time Series (SITS), these archives add a temporal dimension that lets researchers track change systematically. SITS deepens our insight into dynamic environmental processes by revealing patterns and trends that single images cannot capture. Time-series analysis exploits this structure to uncover hidden signals in spatially complex scenes, where short- and long-term processes intertwine \cite{verbesselt2010detecting}. Its main goal is to predict future states from historical observations—an ability essential for forecasting imagery, filling gaps caused by clouds or sensor faults, detecting natural or anthropogenic disturbances \cite{zhu2017}, and assessing ecosystem responses to climate and human pressures.

Effective time-series analysis of satellite imagery requires simultaneously leveraging spatial context and temporal evolution to capture environmental patterns and long-term trends. Spatio-temporal machine-learning models address this need by automatically extracting pixel-level spectral–temporal representations from historical observations, delivering accurate forecasts and deeper insight into ecosystem dynamics \cite{yao2023ringmo}. Training these models with self-supervised objectives unlocks the vast reservoirs of unlabeled data typical in remote sensing, further strengthening predictive performance when annotated samples are limited or incomplete \cite{wang2022self, tao2023self}.

\begin{figure}
    \centering
    \includegraphics[height=0.25\textheight]{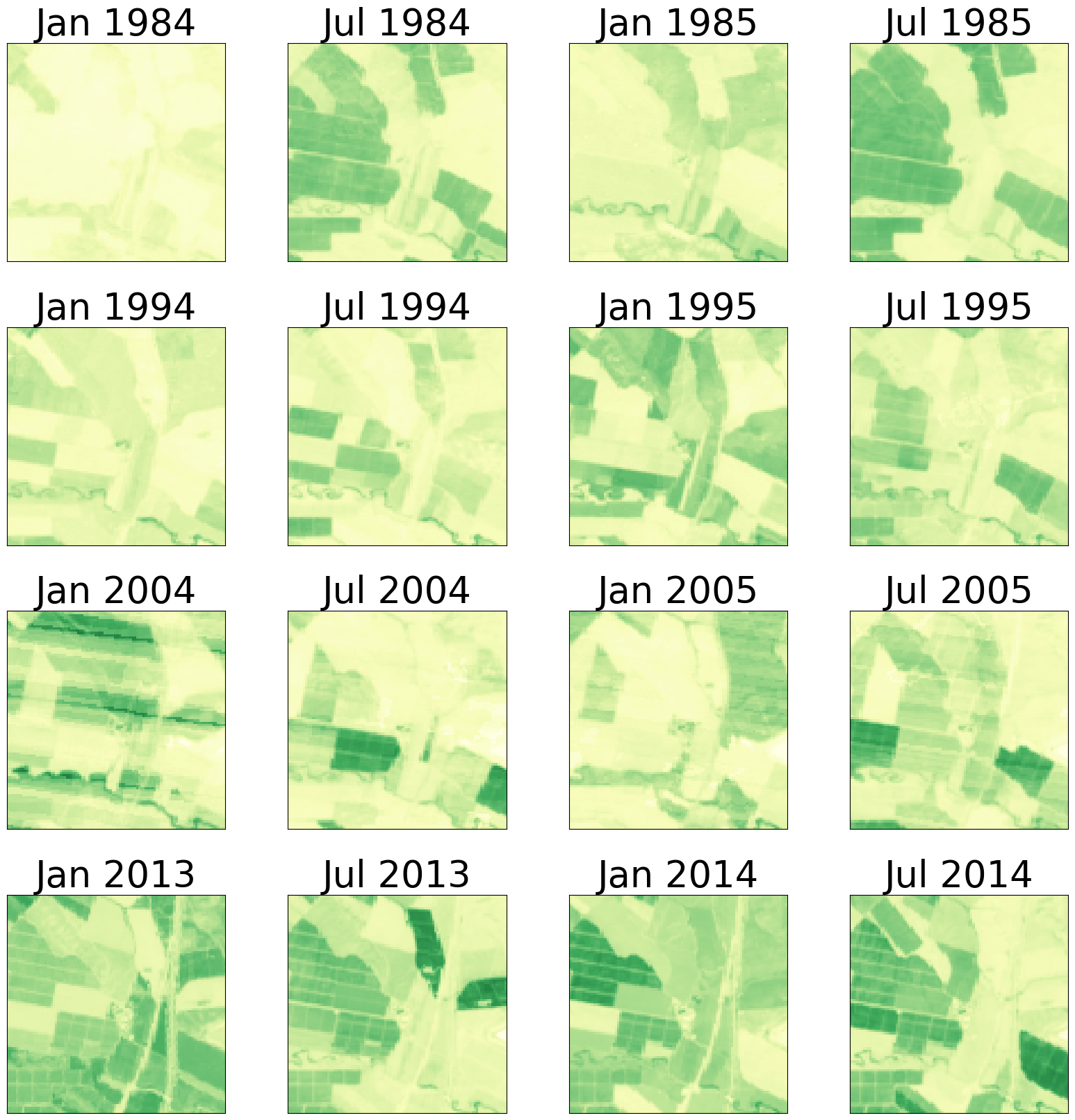}
\caption{Temporal evolution of NDVI for \(100 \times 100\) pixel area centered at 31.7199°N, 34.8140°E. Each panel shows NDVI snapshots for January (Jan) 
and July (Jul) of selected years, illustrating seasonal and inter-annual variations.}
    \label{fig:ndvi-trend}
\end{figure}

In this study, we propose a spatio-temporal transformer-based deep learning model for time-series analysis of satellite imagery. Our model leverages spatio-temporal NDVI data, geographic location, and spatial features to learn from past trends and predict future values. The model is trained using self-supervised learning, enabling it to extract meaningful patterns and relationships from the data without requiring extensive labeled datasets. We apply this approach to the southeastern Mediterranean region, an area severely affected by desertification, frequent rainfall variability, droughts, and human disturbances to natural ecosystems. By addressing these challenges, our model aims to provide valuable insights into the complex interactions between climatic and anthropogenic factors in this vulnerable region (see Figure \ref{fig:ndvi-trend}).

\begin{figure*}
    \centering
    \includegraphics[width=0.95\linewidth]{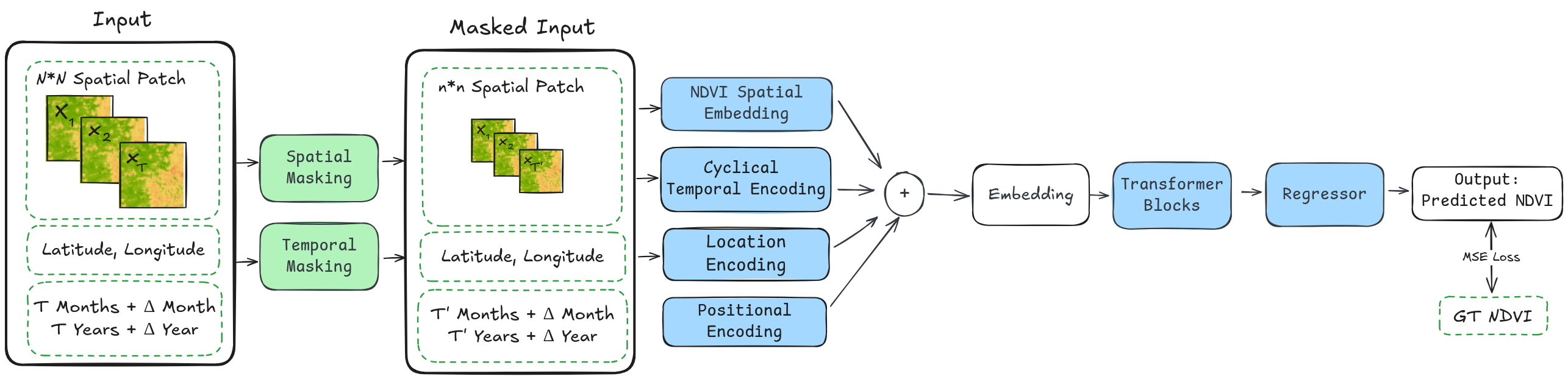}
    \caption{Overview of the proposed framework, illustrating its main components: input sampling and masking, spatio-temporal embedding, transformer-based encoding, and self-supervised learning. The model predicts NDVI values by leveraging spatial, temporal, and location-specific features.}
    \label{fig:training_method}
\end{figure*}

Time-series prediction in remote sensing has traditionally relied on methods such as ARIMA \cite{gomez2016}, Random Forests \cite{pelletier2016assessing}, and Facebook Prophet \cite{taylor2018forecasting}. Although widely used, these approaches often struggle with missing data and the complex, non-linear relationships of satellite imagery time series.

Recent advancements in transformer-based models have transformed time-series analysis by effectively handling long sequences, multivariate correlations, and cross-dimensional dependencies ~\cite{zhou2021informer, zhang2023crossformer, liu2023itransformer}.

In remote sensing, transformers have shown considerable potential for spatio-temporal data modeling. For instance, Earthformer~\cite{gao2022earthformer} use a cuboid attention mechanism for efficient spatiotemporal dependency modeling. SwinSTFM~\cite{chen2022swinstfm} leverages the Swin Transformer architecture for spatiotemporal fusion. RingMo-Sense~\cite{yao2023ringmo} employs a triple-branch architecture to disentangle spatial, temporal, and spatiotemporal features. Presto~\cite{tseng2023lightweight} offers a lightweight transformer-based architecture for spectral pixel time-series analysis.

A significant gap in existing methods for time-series prediction lies in their inability to comprehensively integrate long-term temporal, spatial, spectral, and location-specific data. Most approaches are designed for shorter time sequences (typically up to one year) and fail to address the intricate interactions between these dimensions over extended periods. This gap is particularly evident in heterogeneous landscapes, such as the Mediterranean, where complex seasonality, human-induced changes, climate trends, and location-specific variations demand a unified framework to analyze these factors across multiple scales.

We propose a novel transformer-based model for long-term time-series prediction that integrates spatial, temporal, and location-specific data. Our approach features a scalable embedding framework that captures multi-scale spatial and temporal information, enabling predictions across diverse temporal horizons and spatial resolutions. The model incorporates a transformer architecture designed to effectively handle complex long-term dependencies while adapting to varying input scales and prediction lengths. Additionally, we employ a self-supervised learning process that uses spatial and temporal masking, allowing the model to predict at various scales and resolutions, further enhancing its flexibility and generalization.

Our key contributions include: (1) a versatile embedding and masking framework that supports predictions across any spatial and temporal resolution, (2) a transformer-based architecture tailored for long-term time series, ensuring robust modeling of intricate dependencies, and (3) a systematic evaluation on Landsat NDVI data from the Mediterranean region, analyzing the individual impact of spatial resolutions, forecast horizons, and historical sequence lengths on prediction accuracy, thus enabling highly adaptable and precise long-term time-series predictions.

\section{Methodology}

Figure \ref{fig:training_method} illustrates the proposed framework, comprising four stages: \textbf{(1) Patch Sampling and Masking} — for each target pixel, a surrounding patch of predefined size and its sequence of preceding time steps are randomly sampled; \textbf{(2) Spatio-Temporal Embedding} — spectral, temporal, and spatial-location features are embedded to encode the multi-dimensional input; \textbf{(3) Transformer-Based Encoding}— the embedded inputs are processed by a transformer encoder, followed by a regressor that predicts future NDVI values from the learned representation; \textbf{(4) Self-Supervised Learning}— predicted values are compared with the observed ones, enabling training without explicit labels.

Our proposed method treats time-series prediction as a self-supervised learning task. By leveraging the temporal dynamics inherent in long-term satellite imagery, we train a deep-learning model without the need for labeled data. The process involves providing the model with sequences of past satellite imagery, including spatial patches centered around each pixel, and tasking it to predict subsequent NDVI values for each pixel. These predictions are then compared with the actual observed values in the time-series data.

The training objective minimizes the discrepancy between the predicted and observed NDVI values. This approach takes advantage of the spatio-temporal structure of satellite imagery, allowing the model to learn patterns and trends from both historical data and the spatial environment surrounding each pixel. As a result, the model effectively captures complex dependencies without requiring manual labeling.

Formally, we define the input as a time-series sequence containing spatial, temporal, and location context:
\begin{equation}
O = \{(X_t, M_t, Y_t, \text{lat}, \text{lon}) \mid t = 0, \ldots, T\}
\end{equation}
where $T$ denotes the length of the past temporal sequence, $X_t \in \mathbb{R}^{N \times N}$ corresponds to the NDVI values within a spatial patch of size $N \times N$ at time $t$, $M_t$ identifies the month associated with time $t$, $Y_t$ specifies the year at time $t$, and $\text{lat}$ and $\text{lon}$ provide the latitude and longitude of the central pixel within the patch.

The prediction target consists of a future month and year, denoted as \( M_{T+\Delta} \) and \( Y_{T+\Delta} \), which specify the future timestamp for prediction. The model's task is to forecast the NDVI value for the central pixel of the spatial patch at this future time point \( T + \Delta \). This prediction task can be expressed as:
\begin{equation}
\hat{x}_{T+\Delta} = f(O, M_{T+\Delta}, Y_{T+\Delta})
\end{equation}
where \( f \) represents the transformer-based deep learning model. The model learns to predict the NDVI value for the central pixel by leveraging the past temporal sequence, spatial patch data, location context, and future time information.

The predicted value \( \hat{x}_{T+\Delta} \) is compared to the observed value \( x_{T+\Delta} \) using a loss function \( L(\hat{x}_{T+\Delta}, x_{T+\Delta}) \). Through iterative backpropagation, the model's parameters are optimized to minimize this loss, enhancing its ability to predict NDVI values accurately over time.

\subsection{Input Sampling and Masking}  
The first stage of our framework involves sampling and masking subsets of a satellite imagery time series to train the model on diverse temporal sequences and spatial patch sizes.

For each pixel \( X \), associated with a specific date characterized by month \( M \in \{0, \ldots, 12\} \), year \( Y \in \{1984, \ldots, 2024\} \), and its geographic location (latitude and longitude), we extract a spatial patch of size \( N \times N \) centered around the pixel. Additionally, we select a temporal sequence of length \( T \), which contains: \( X_t \), the NDVI values in a spatial patch of size \( N \times N \) for each time step \( t \); \( M_t \), the month corresponding to time \( t \); and \( Y_t \), the year corresponding to time \( t \).

We apply the following random masking operations to diversify the training data: (1) \textbf{Spatial masking}—select a patch size \(n < N\) and set to zero all NDVI values outside the resulting \(n \times n\) window; (2) \textbf{Temporal masking}—choose a prefix length \(T' < T\) and mask every observation and month–year token that precedes \(T'\); and (3) \textbf{Future-horizon sampling}—draw \(\Delta\) uniformly from \(\{1,\dots,Y_{\text{max}}-T\}\), where \(\Delta\) is the number of timestamps beyond the last observed step to be forecast, thereby presenting the network with both near-term and multi-year targets (for small and large \(\Delta\), respectively).
Together, these three augmentations span varied spatial, temporal, and horizon scales, enabling one model that generalizes well over diverse forecasting horizons.

\subsection{Spectral, Temporal, and Location Embedding}
The observation embedding layer transforms the input sequence \( O = \{(X_t, M_t, Y_t, \text{lat}, \text{lon}) \mid t = 0, \ldots, T\} \cup \{(M_{T+\Delta}, Y_{T+\Delta})\} \) into a high-dimensional feature space using the following components:

\textbf{NDVI Spatial Embedding:} NDVI patches \( \{X_t\}_{t=0}^T \) (\( N \times N \)) are flattened and projected into a higher-dimensional vector space via a linear layer, capturing spatial variability.

    \textbf{Cyclical Temporal Encoding:} Temporal data (\( \{M_t, Y_t\}_{t=0}^T \)) is represented by transforming months into cyclical features as \( [\sin(2 \pi M_t / 12), \cos(2 \pi M_t / 12)] \), while years are normalized relative to the first year in the dataset and then linearly projected. The target month (\( M_{T+\Delta} \)) and year (\( Y_{T+\Delta} \)) are appended to the sequence to indicate the prediction timestamp.

\textbf{Location Encoding:} Latitude/longitude (\( \text{lat}, \text{lon} \)) are transformed into 3D Cartesian coordinates (\( x, y, z \)) on a unit sphere as \( x = \cos(\text{lat}) \cdot \cos(\text{lon}), \, y = \cos(\text{lat}) \cdot \sin(\text{lon}), \, z = \sin(\text{lat}) \), and projected into a high-dimensional embedding.

\textbf{Positional Encoding:} Sinusoidal positional encoding \( PE(t) \) is added to preserve sequential order: \( PE(t) = [\sin(2 \pi kt), \cos(2 \pi kt) \mid k = 0, \ldots, d/2] \), where \( d \) is the embedding dimension.

The final embedding for the entire input sequence is obtained by concatenating the NDVI embeddings, temporal encodings, and location encodings for all time steps \( t = 0, \ldots, T \) and the target timestamp (\( T + \Delta \)). This concatenated representation is projected into the embedding dimension of the transformer model using a linear layer. The positional encoding is then added to the projected embeddings via element-wise summation to incorporate the sequential order of the data.

\subsection{Transformer Encoder and Final Regressor}

The embedded feature sequence is processed by transformer encoder layers, using multi-head attention to capture temporal dependencies. Each layer refines the input data, encoding complex spatio-temporal patterns.

The final transformer output at the last time step is passed to a regression head—a fully connected network with activations and dropout—mapping the representation to the predicted NDVI value. This architecture captures spatio-temporal dependencies for accurate NDVI prediction.

\subsection{Training via Self-Supervised Learning}
The model is trained using a self-supervised approach. Leveraging past spatio-temporal observations, the transformer encodes dependencies, while the regressor predicts the NDVI value for the target time point. The predicted value, \( \hat{x}_{T+\Delta} \), is compared to the observed value, \( x_{T+\Delta} \), using a loss function \( L(\hat{x}_{T+\Delta}, x_{T+\Delta}) \). This loss guides parameter updates via backpropagation, refining the model's forecasting accuracy.

\section{Experimental Results}
\begin{table}[ht]
\centering
\caption{Performance Metrics for Different Spatial and Sequence Configurations}
\label{tab:metrics}
\resizebox{\columnwidth}{!}{%
\begin{tabular}{@{}lccccc@{}}
\toprule
Spatial/Sequence & Sequence 1 & Sequence 5 & Sequence 10 & Sequence 15 & Sequence 20 \\ \midrule
Patch 1×1 & MAE: 0.096 & MAE: 0.098 & MAE: 0.070 & MAE: 0.057 & MAE: 0.025 \\
          & R\textsuperscript{2}: 0.092 & R\textsuperscript{2}: 0.225 & R\textsuperscript{2}: 0.535 & R\textsuperscript{2}: 0.678 & R\textsuperscript{2}: 0.922 \\ \midrule
Patch 3×3 & MAE: 0.098 & MAE: 0.101 & MAE: 0.072 & MAE: 0.054 & MAE: 0.024 \\
          & R\textsuperscript{2}: 0.042 & R\textsuperscript{2}: 0.179 & R\textsuperscript{2}: 0.525 & R\textsuperscript{2}: 0.706 & R\textsuperscript{2}: 0.926 \\ \midrule
Patch 5×5 & MAE: 0.098 & MAE: 0.102 & MAE: 0.073 & MAE: 0.051 & MAE: 0.025 \\
          & R\textsuperscript{2}: 0.048 & R\textsuperscript{2}: 0.166 & R\textsuperscript{2}: 0.507 & R\textsuperscript{2}: 0.723 & R\textsuperscript{2}: 0.924 \\ \midrule
Patch 7×7 & MAE: 0.098 & MAE: 0.104 & MAE: 0.073 & MAE: 0.050 & \textbf{MAE: 0.024} \\
          & R\textsuperscript{2}: 0.044 & R\textsuperscript{2}: 0.147 & R\textsuperscript{2}: 0.515 & R\textsuperscript{2}: 0.736 & \textbf{R\textsuperscript{2}: 0.927} \\ \midrule
Patch 9×9 & MAE: 0.098 & MAE: 0.104 & MAE: 0.071 & MAE: 0.049 & MAE: 0.024 \\
          & R\textsuperscript{2}: 0.027 & R\textsuperscript{2}: 0.143 & R\textsuperscript{2}: 0.531 & R\textsuperscript{2}: 0.747 & R\textsuperscript{2}: 0.925 \\ \bottomrule
\end{tabular}%
}
\end{table}

\begin{figure*}[t]
    \centering
    \includegraphics[width=0.8\linewidth]{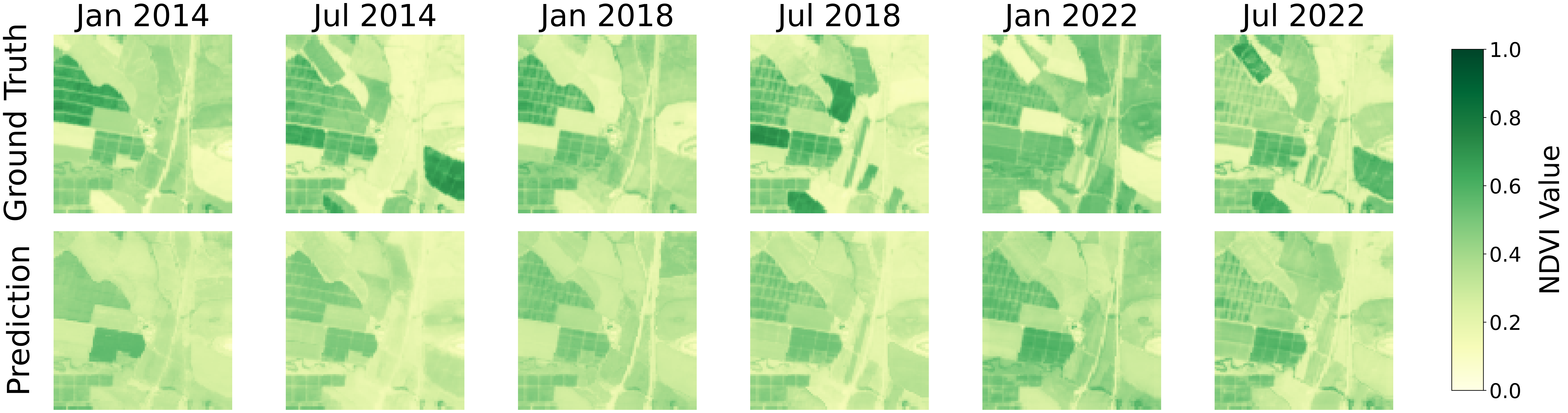}
    \caption{Comparison of ground truth and predicted NDVI values over time for a 100$\times$100 pixel area centered at 31.7199°N, 34.8140°E. Results are based on a spatial patch size of \( N = 9 \) and a temporal sequence length of \( T = 20 \), demonstrating the model's temporal prediction accuracy across various years.}
    \label{fig:fig-results}
\end{figure*}

\subsection{Study Area and Dataset}
We evaluated the proposed method using Landsat imagery (Missions 5, 7, 8, and 9) spanning 1984–2024 over Israel. The study region represents Mediterranean climates, marked by high spatial and temporal variability, with prolonged dry periods and short, intense rainfall events \cite{faran2020}.

The dataset encompasses an area of $53.94 \times 37.35$[$\rm{km}^2$], represented as an image of $1798 \times 1245$ pixels with a spatial resolution of 30[m] per pixel, derived from Google Earth Engine L2 products. We created annual composites for January ("Winter") and July ("Summer") by averaging NDVI values from scenes with $<$ 20\% cloud cover. Data from 1984 to 2013 were used for training, while data from 2014 to 2024 were used for testing.

\subsection{Implementation and Parameters}
The model uses three embedding dimensions: 128 for NDVI, 8 for year, and 8 for latitude/longitude. Using a linear layer, these embeddings are combined and projected into a final size of 256, which serves as the transformer input. The input is processed through three transformer encoding blocks, each with eight attention heads. A dropout rate of 0.3 is applied after the embedding layer and each transformer block.

The model was trained for 30 epochs with a learning rate of $2 \times 10^{-3}$, using Mean Absolute Error (MAE) as the loss function and the Adam optimizer. Performance was evaluated using MAE and the coefficient of determination, $\mathrm{R}^2$. The dataset and full implementation are available in the following repository: \url{https://github.com/FaranIdo/stpred}.

\subsection{Spatial and Temporal Evaluation}
We trained and evaluated the model on randomly selected future dates (month and year) given a past temporal sequence, ensuring that the model learns to predict changes over varying time intervals. This approach tests the model's robustness in capturing temporal dependencies and predicting future vegetation states.

As shown in Table~\ref{tab:metrics}, increasing the patch size beyond \(7 \times 7\) pixels (\(\sim210\,[\text{m}] \times 210\,[\text{m}]\)) yielded no extra accuracy gain. At this scale, one window already covers a typical homogeneous vegetation unit, so larger patches mostly mix adjacent areas with different cover types and weaken the signal. Further improvement is likely with higher-resolution imagery that can pick up finer spatial patterns.

In contrast, the temporal sequence length had a more substantial impact on model performance, with longer sequences consistently resulting in better metrics, including noticeable reductions in MAE and improvements in {R\textsuperscript{2}} scores. This indicates that providing the model with a longer temporal context enables it to learn patterns and trends more effectively.

Figure~\ref{fig:fig-results} demonstrates a comparison of ground-truth and predicted NDVI. The model follows long-term trends well but misses some abrupt, human-driven shifts (e.g., land-use change). Adding a Land-Use Change Indicator, i.e., a binary channel from annual land-cover maps, or a lightweight change-point detector, could improve responsiveness to such events, and is left for future work. Despite these challenges, the model effectively identifies and predicts the overall dynamics of vegetation over time, showcasing its utility for long-term NDVI forecasting.

\section{Conclusion}

In this study, we proposed a novel spatio-temporal transformer-based model for long-term NDVI prediction, leveraging satellite image time-series data. By integrating spatial, temporal, and location-specific information, the model effectively captures complex dependencies and trends in environmental data. Our approach combines a spatio-temporal masking scheme, scalable embedding framework, and transformer encoder for long-sequence modeling, enabling accurate NDVI predictions across diverse spatial and temporal horizons. The framework was evaluated on Landsat NDVI data from the Mediterranean region, demonstrating its ability to handle diverse configurations and providing valuable insights into the effects of spatial scales, temporal horizons, and historical sequence lengths on prediction accuracy.

Our work advances remote sensing methodologies by addressing the limitations of traditional approaches in modeling heterogeneous landscapes over extended periods. Future work will focus on incorporating additional environmental variables, scaling to larger datasets, and exploring applications in other regions and domains. We also aim to investigate Vision Transformer (ViT) architectures to better capture spatial information within satellite imagery, enabling more effective modeling of complex spatio-temporal patterns.

\small
\bibliographystyle{IEEEtranN}
\bibliography{references}

\end{document}